%% file: main.tex
\pdfoutput=1
\documentclass[10pt,journal,letterpaper]{IEEEtran}
\usepackage[T1]{fontenc}
\usepackage{amsmath,amssymb,mathtools}
\usepackage{graphicx,booktabs}
\usepackage{cite}
\usepackage{microtype}
\usepackage{xcolor}
\definecolor{linkblue}{RGB}{20,74,127}
\usepackage[breaklinks,colorlinks,linkcolor=linkblue,citecolor=linkblue,urlcolor=linkblue]{hyperref}
\usepackage[capitalize,noabbrev]{cleveref}
\crefname{figure}{Fig.}{Figs.}
\Crefname{figure}{Fig.}{Figs.}
\crefname{table}{Table}{Tables}
\crefname{equation}{Eq.}{Eqs.}
\Crefname{equation}{Eq.}{Eqs.}

\newcommand{\papertitle}{GlyphTune: Controlling Stroke Deformation for Chinese Semantic Typography}
\hypersetup{pdftitle={\papertitle},pdfauthor={Kunchong Shi and Jing Zhang}}

\begin{document}
\title{\papertitle}
\author{Kunchong~Shi and Jing~Zhang%
\thanks{Kunchong Shi and Jing Zhang are with East China University of Science and Technology, Shanghai, China. \textit{(Corresponding author: Jing Zhang.)}\protect\newline E-mail: \href{mailto:kcshi@mail.ecust.edu.cn}{kcshi@mail.ecust.edu.cn}, \href{mailto:jingzhang@ecust.edu.cn}{jingzhang@ecust.edu.cn}.}}
\maketitle

\input{sec/0_abstract}
\input{sec/1_intro}
\input{sec/2_formatting}
\input{sec/3_finalcopy}

\phantomsection
\addcontentsline{toc}{section}{LLM Usage Statement}
\section*{LLM Usage Statement}
GPT-6.1 Sol was used for language polishing and editorial revision of the manuscript. Qwen3.8 was used for scene-prompt synthesis, converting character and concept inputs into scene descriptions as illustrated in Fig.~\ref{fig:framework}(a). The authors retain full responsibility for the final manuscript, methodology, experimental results, and conclusions.

\bibliographystyle{IEEEtran}
\bibliography{main}

\input{sec/X_suppl}
\end{document}

%% file: sec/0_abstract.tex
\begin{abstract}
Scene-level Chinese semantic typography requires strokes to depict objects while retaining the structural cues for character recognition. We present GlyphTune, a vector optimization framework that couples reference-based geometric regularization with diffusion-based semantic guidance on shared editable B\'{e}zier paths. Structure-Preserving Deformation Regularization (SPDR) combines point-, skeleton-, and region-level geometric regularization to regulate control-point placement, stroke-core coverage, and regional foreground occupancy, respectively. Path-Selective Score Distillation (PSSD) uses supplied role--stroke associations to select and independently render path subsets for role-conditioned masked distillation, restricting each local branch's direct gradients to its selected paths. Joint optimization with scene-level diffusion guidance produces editable SVG components. Ablations support complementary roles for core coverage and occupancy control and show an incremental role-level alignment gain from PSSD. GlyphTune achieves the highest mean scene- and role-level image--text alignment scores among the evaluated methods and improves OCR accuracy over ScDiff by 7.40 percentage points. The code of GlyphTune is available at the following address: {\urlstyle{same}\mbox{\url{https://github.com/JingVIPLab/GlyphTune}}}.
\end{abstract}

%% file: sec/1_intro.tex
\section{Introduction}
\label{sec:intro}

\begin{figure}[!t]
\centering
\includegraphics[width=\linewidth]{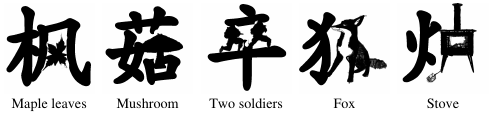}
\caption{Chinese semantic typography generated by GlyphTune across varied stroke configurations and visual concepts. Selected stroke groups adopt object contours, while retained strokes provide the surrounding character context.}
\label{fig:additional-results}
\end{figure}

\IEEEPARstart{S}{emantic} typography conveys textual and pictorial meaning through a shared visual form ~\cite{wordasimage,dsfusion,khattat,scdiff}. Chinese characters provide strokes and stroke groups that can serve as geometric units for depicting objects. In scene-level Chinese semantic typography, selected groups represent different objects within a recognizable character, as illustrated in \cref{fig:additional-results}. Each group thus contributes both to the character's identity and to the visual meaning of the scene. Generating such designs requires control over how object shapes emerge from the stroke geometry.

These two functions place different demands on deformation. Consider the character zu in \cref{fig:additional-results}, where two human-shaped stroke groups depict two soldiers. Forming recognizable heads, torsos, and limbs requires local contour variation, while the stroke arrangement, stroke-core coverage, and neighboring gaps must remain compatible with the character. Closely fitting the reference outline can restrict such variation; relaxing structural control can instead leave stroke bodies uncovered or merge neighboring regions. The challenge is to constrain the geometric properties supporting character recognition while retaining the freedom needed for object depiction. In multi-role compositions, semantic descriptions must also guide the paths responsible for their intended objects.

Existing methods constrain glyph deformation and localize semantic content. Word-As-Image ~\cite{wordasimage} and VecDesigner ~\cite{vecdesigner} use shape and control-point regularization, while ScDiff ~\cite{scdiff} combines regional semantic alignment with distance-transform supervision. However, the effects of these controls on rendered stroke structure are not interchangeable: positional constraints do not directly ensure stroke-core coverage, and coverage alone does not prevent foreground from filling neighboring gaps. Stronger reference-shape constraints can also limit object-specific contour variation. Likewise, image-space semantic localization does not by itself isolate the vector parameters responsible for a role, since a composite region can contain contributions from multiple path groups. SVGDreamer++ ~\cite{svgdreamerpp} provides independent object rendering for reconstruction; the challenge here is to couple such path-specific supervision with glyph-structure regularization during role-conditioned semantic deformation.

We therefore coordinate point-, skeleton-, and region-level geometric regularization with semantic guidance on shared editable paths. Point-level regularization governs control-point placement relative to reference stroke support; skeleton-level regularization penalizes missing foreground around stroke cores; and region-level regularization constrains foreground extent and discourages intrusion into neighboring gaps. Their joint use addresses positional drift, core loss, and foreground merging while allowing local object contours to vary. Role-conditioned guidance is applied to the associated path subsets, so that each group's structural constraints and semantic updates act on the same vector parameters.

We instantiate this idea in GlyphTune, a vector optimization framework for scene-level Chinese semantic typography. Given a reference glyph and supplied role–stroke associations, GlyphTune optimizes Bézier paths for selected stroke groups. Structure-Preserving Deformation Regularization (SPDR) implements the three geometric levels, while Path-Selective Score Distillation (PSSD) independently renders role-associated path subsets for masked local score distillation. Together with scene-level diffusion guidance, these components jointly shape the shared paths, using differentiable rasterization ~\cite{diffvg} to connect image-space supervision to the vector parameters. The optimized paths remain editable as SVG components. On the evaluation set, GlyphTune achieves the highest mean scene- and role-level image–text alignment scores among the compared methods and improves OCR accuracy over ScDiff by 7.40 percentage points.

Our contributions are threefold:

\begin{itemize}

\item  We present GlyphTune for constructing visual scenes from Chinese stroke geometry. Character structure and object depiction are optimized on the same editable paths, with geometric regularization and scene- and role-conditioned guidance jointly controlling their deformation.
\item  We introduce SPDR to retain character structure as stroke contours adapt to scene objects. It coordinates \mbox{point-,} \mbox{skeleton-,} and region-level geometric regularization to govern path placement, stroke-core coverage, and neighboring negative space, addressing complementary causes of structural degradation.
\item  We develop PSSD to make role-conditioned score distillation selective over vector parameters. Independent rendering of role-associated path subsets confines each role branch's direct gradients to the selected paths, connecting local descriptions to the editable geometry that depicts the intended objects.

\end{itemize}

\begin{figure*}[!t]
  \centering
  \includegraphics[width=\textwidth]{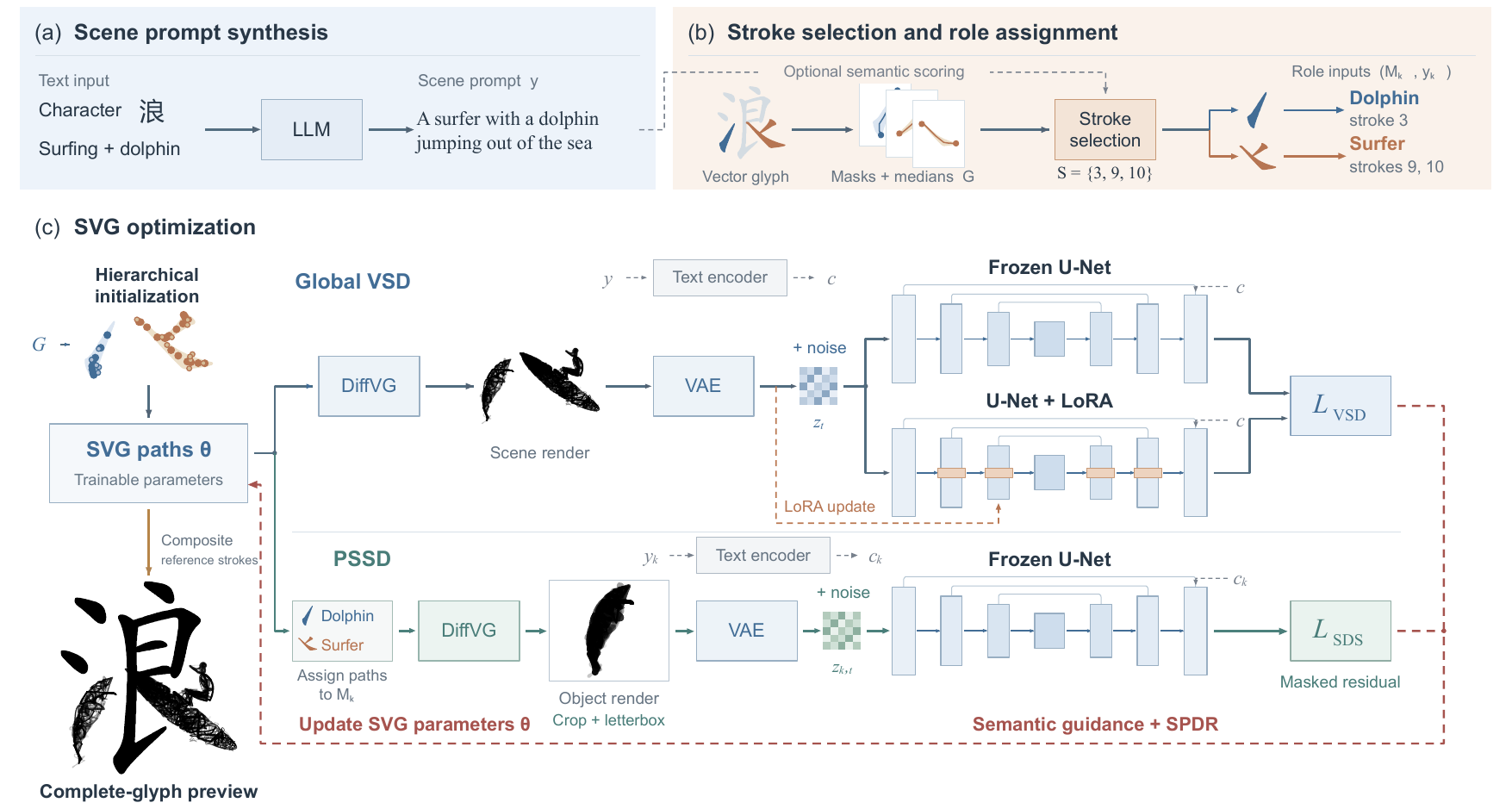}
  \caption{Overview of GlyphTune. (a,b) Scene descriptions and role--stroke associations define global and local semantic conditions. (c) SPDR regularizes path placement, medial coverage, and regional occupancy, while PSSD distills role descriptions through independently rendered path subsets. Joint optimization of the shared paths under global diffusion guidance yields editable SVG components.}
  \label{fig:framework}
\end{figure*}

%% file: sec/2_formatting.tex
\section{Related Work}
\label{sec:related}

\subsection{Semantic Typography}
Semantic typography couples semantic expression with the retention of character identity. Whole-glyph concept conditioning allows letterforms to acquire an object's appearance, while outline regularization, glyph discrimination, or OCR supervision encourages legibility ~\cite{khattat,wordasimage,dsfusion,anythingtoglyph}. This formulation expresses a concept through an edited glyph, but a single global description does not explicitly assign distinct semantic roles to neighboring stroke groups.

Regional methods refine the semantic unit through stroke selection~\cite{typedance}, subject–surrounding decomposition~\cite{vitaglyph}, and token–region alignment~\cite{scdiff}. ScDiff~\cite{scdiff} additionally couples regional correspondence with distance-transform supervision, explicitly addressing both localization and shape regulation. The shared advance is to specify which parts of a glyph should convey particular concepts.

\subsection{Glyph Structure Modeling and Deformation}
The main distinction among geometric regularizers is what they measure. Medial stroke representations~\cite{strokestyles} expose the structure on which geometric priors can be built. OracleFusion~\cite{oraclefusion} combines component-level spatial guidance with directional constraints on vectors linking skeleton and contour points, while VecDesigner~\cite{vecdesigner} couples reference-image guidance with Procrustes alignment and control-point relationship penalties. These geometric terms measure changes in point configurations; they do not directly measure missing foreground around a stroke core or intrusion into an adjacent gap.

Foreground and layout objectives regulate complementary properties. Distance-transform supervision~\cite{scdiff} constrains shape support, while silhouette fitting, collision penalties, deformation regularizers, and OCR supervision coordinate word-level shape and readability~\cite{mstypography}. Occupancy-first generation~\cite{telligram} separates semantic support formation from readable glyph realization. The distinction is therefore between the properties being supervised—point relationships, rendered foreground, and character layout—not simply the presence of points, skeletons, or masks.

\subsection{Text-Guided Vector Synthesis}
Text-to-vector optimization propagates semantic supervision through rendered images to editable path parameters~\cite{diffvg,live,neuralsvg,nivel}. Image–text objectives and diffusion distillation provide such supervision ~\cite{clipdraw,clipasso,clipvg,vectorfusion,diffsketcher}, including variational distillation (VSD)~\cite{prolificdreamer} and its vectorized particle-based forms~\cite{svgdreamer}. Local control therefore depends both on the spatial extent of guidance and on which parameter blocks contribute to its rendered input.

Attention-, box-, and region-based controls~\cite{multidiffusion,attendexcite,boxdiff} specify where concepts should appear. A masked objective evaluated on a composite rendering can still propagate gradients to multiple contributing path groups. Parameter-level organization complements this spatial control: exemplar customization~\cite{svgcustomization,vectorpainter} establishes semantic path correspondence, and SVGDreamer++~\cite{svgdreamerpp} independently renders object subsets for mask-based reconstruction in its HIVE stage. These alignment and reconstruction objectives make path groups available for targeted supervision.

\subsubsection*{Summary}
Prior work provides regional semantic localization, glyph-structure constraints, and object-level vector organization. The remaining challenge is to coordinate role-specific updates on the intended stroke paths while retaining stroke-core coverage and neighboring negative space within a Chinese glyph.

%% file: sec/3_finalcopy.tex
\section{Method}
\label{sec:method}

\subsection{Problem Formulation}
\label{sec:overview}

Given a reference character and a scene description $y$, we optimize selected strokes under supplied role--stroke associations. Each reference stroke $s$ provides a mask $M_s$ and a centerline $\Gamma_s$; their selected union defines the editable region $M$. A role condition $(M_k,y_k)$ associates an object description with a stroke or stroke-group mask. One role may span several strokes and be depicted by multiple primitives, without requiring the path count to match the stroke count.

The editable primitives have parameters $\theta=\{P_i,C_i\}_{i=1}^{N}$, where $P_i$ contains path control points and $C_i$ contains appearance parameters. Structure-guided initialization distributes paths along the reference centerlines and within stroke interiors. DiffVG~\cite{diffvg} maps them to the editable rendering $I_\theta=\mathcal R(\theta)$. The masks and centerlines remain structural references as the paths deform. Fixed reference strokes are composited afterwards for complete-glyph visualization.

GlyphTune combines geometric regularization with scene- and role-conditioned semantic guidance on shared editable paths (\cref{fig:framework}). SPDR regulates reference-based stroke geometry, while PSSD applies masked distillation to independently rendered role-associated path subsets. We first describe SPDR, then present PSSD and their joint optimization with scene-level guidance.

\subsection{Structure-Preserving Deformation Regularization}
\label{sec:spdr}

SPDR combines three complementary levels of geometric regularization: point-level regularization discourages control points from leaving the reference support, skeleton-level regularization encourages rendered foreground to cover reference stroke cores, and region-level regularization regulates foreground occupancy within and around the reference stroke regions. Control-point support alone does not ensure stroke-core coverage, while core coverage alone does not prevent expansion into neighboring gaps. These terms are optimized jointly to preserve character structure while accommodating local contour variation. Let $O$ denote the contrast-based foreground occupancy of $I_\theta$ and $O_g$ its grayscale counterpart. We combine the three structural groups as
\begin{equation}
\begin{aligned}
\mathcal L_{\mathrm{SPDR}}={}&
\lambda_p\mathcal L_{\mathrm{support}}
+\mathcal L_{\mathrm{skel}}+\mathcal L_{\mathrm{occ}},\\
\mathcal L_{\mathrm{occ}}={}&
\lambda_d\mathcal L_{\mathrm{SDF}}
+\mathcal L_{\mathrm{occ,aux}}.
\end{aligned}
\label{eq:spdr}
\end{equation}
where $\mathcal L_{\mathrm{occ,aux}}$ contains weighted overflow, foreground--background contrast, and negative-space penalties. The component energies are defined below; the occupancy maps, reference-field construction, and auxiliary terms are specified in the supplementary material.

\subsubsection*{Point-Level Support Regularization}
Following structure-guided initialization, we regulate path placement without point-to-point outline matching through a one-sided distance penalty at the control-point set $\mathcal P\subset\mathbb R^2$. The normalized signed field $D_M$ is positive inside $M$ and negative outside:
\begin{equation}
\mathcal L_{\mathrm{support}}
=\frac{1}{|\mathcal P|}\sum_{p\in\mathcal P}
\big[-D_M(\bar p)\big]_+,
\label{eq:support}
\end{equation}
Here, $[u]_+=\max(u,0)$ and $\bar p$ clamps sampling coordinates to the canvas. Nonnegative distance samples incur no penalty, leaving interior control-point motion available for semantic deformation. This term regulates positions at which the field is sampled; it does not determine how the resulting curves occupy the stroke interior. We therefore supervise the rendered foreground through coverage and regional occupancy.

\subsubsection*{Skeleton-Level Coverage Regularization}
We penalize missing foreground around the reference stroke cores using four fixed fields: $W_c,W_e$ for centerline and endpoint neighborhoods, and $W_s,W_b$ for skeletal and branch neighborhoods. The first pair uses Gaussian distance profiles with local interior-distance modulation. Per-stroke fields are combined by a maximum and clipped to the selected-stroke union. The second pair is constructed by dilating the reference mask skeleton and its detected branch locations. These fields encode the longitudinal extent and internal organization of the selected strokes.

For a fixed nonnegative field $W$, the normalized uncovered fraction is
\begin{equation}
\mathcal C(W,O)=\frac{\sum_x W(x)(1-O(x))}{\sum_x W(x)+\varepsilon},
\qquad\varepsilon>0.
\label{eq:coverage-deficit}
\end{equation}
and the coverage energy is
\begin{equation}
\begin{aligned}
\mathcal L_{\mathrm{skel}}={}&
\lambda_c\mathcal C(W_c,O_g)
+\lambda_e\mathcal C(W_e,O_g)\\
&+\lambda_s\mathcal C(W_s,O)
+\lambda_b\mathcal C(W_b,O).
\end{aligned}
\label{eq:skeletal}
\end{equation}
The targets stay fixed as the generated contours change. They penalize uncovered reference cores without prescribing the outer shape of the depicted object. Normalization measures the uncovered fraction of each reference field, rather than increasing the penalty simply because the field covers a larger area.

The coverage deficit is non-increasing in its occupancy argument:
\begin{equation*}
\frac{\partial\mathcal C(W,O)}{\partial O(x)}
=-\frac{W(x)}{\sum_u W(u)+\varepsilon}\le0.
\end{equation*}
The same property holds for $O_g$. Consequently, adding foreground can satisfy coverage even when the added ink extends into neighboring spaces. Core retention and foreground separation therefore require distinct supervision.

\subsubsection*{Region-Level Occupancy Regularization}
We regulate foreground extent with distance-weighted interior retention, exterior suppression, and soft boundary matching:
\begin{equation}
\begin{aligned}
\mathcal L_{\mathrm{SDF}}={}&
\left\langle w_{\mathrm{in}}(1-O)\right\rangle_M\\
&+\kappa\left\langle(w_{\mathrm{out}}O)^2\right\rangle_{1-M}
+\eta_{\mathrm{bd}}\mathcal L_{\mathrm{bd}}.
\end{aligned}
\label{eq:sdf}
\end{equation}
The brackets denote region-normalized means. We use $w_{\mathrm{in}}=D_M$ on interior pixels and $w_{\mathrm{out}}=1+2\rho_-^2$ on exterior pixels, where $\rho_-$ is the normalized distance to $M$. Interior weighting emphasizes the stroke body, while exterior weighting increases the cost of foreground farther from the reference support. Boundary matching compares occupancy with a smooth target in a narrow reference band:
\begin{equation}
\begin{aligned}
\mathcal L_{\mathrm{bd}}={}&\frac{1}{HW}\sum_{x\in\Omega}B_\delta(x)\\
&\cdot\left[O(x)-\sigma(aD_M(x))\right]^2,
\end{aligned}
\label{eq:boundary}
\end{equation}
Here, $\Omega$ is the $H\times W$ pixel domain, $B_\delta(x)=\mathbf1[|D_M(x)|<\delta]$, and $\sigma$ is the logistic sigmoid. The parameters $a$ and $\delta$ set transition sharpness and band width. Distance normalization and boundary parameters are specified in the supplementary material.

The regional terms evaluate foreground both within and around the reference strokes. An expanded silhouette may retain core coverage while still incurring exterior and gap penalties. Conversely, suppressing surrounding foreground does not replace coverage of the stroke body. Combined with the support term, these energies constrain the placement and extent of the paths while allowing their local contour configuration to respond to object descriptions.

\subsection{Path-Selective Score Distillation}
\label{sec:role-guidance}

Alongside SPDR's geometric regularization, Path-Selective Score Distillation (PSSD) provides role-level semantic guidance to encourage selected path subsets to depict their assigned roles. PSSD associates paths with reference role masks, rasterizes each selected subset independently, and applies distillation conditioned on the corresponding role description. Independent rasterization makes each local image depend only on the selected paths, while a spatial mask specifies where the distillation residual is applied within that image. The resulting role-specific semantic gradients are combined with scene-level guidance and geometric regularization to jointly optimize the shared editable paths.

Before each local update, a path is assigned to the role mask containing the largest positive number of its stored control points. Paths with no positive count remain unassigned. We recompute the index sets $\mathcal I_k$ from the current geometry and hold the discrete assignments constant during differentiation. For each nonempty subset, the local view is
\begin{equation}
I_k=T_k\!\left(\mathcal R_{\mathrm{loc}}
(\theta_{\mathcal I_k})\right),
\label{eq:local-render}
\end{equation}
where $\mathcal R_{\mathrm{loc}}$ renders the selected paths, and $T_k$ crops, pads, and resizes the result around the reference role mask. Local and global views share control points and colors; view-specific rendering settings are given in the supplementary material. The crop is anchored to the reference region, whereas subset membership follows the current geometry. Entire selected paths are rasterized before the fixed crop is applied.

Let $z_k=E(I_k)$, where $E$ is the variational autoencoder (VAE) encoder. Gaussian noise $\epsilon_k$ gives $z_{k,t}=\alpha_tz_k+\sigma_t\epsilon_k$, with diffusion coefficients $\alpha_t,\sigma_t$~\cite{ddpm,ddim}. Applying the same view transformation to the dilated role mask gives the latent mask $\widetilde M_k$. The frozen teacher prediction $\widehat\epsilon_\psi$ under classifier-free guidance~\cite{cfg} yields the role-conditioned SDS~\cite{dreamfusion} estimate
\begin{equation}
\begin{aligned}
g_k=\mathbf J_k^{\top}\Big[&w_{\mathrm{SDS}}(t)\widetilde M_k\odot\\
&\big(\widehat\epsilon_\psi(z_{k,t},t,y_k)-\epsilon_k\big)\Big],
\end{aligned}
\label{eq:role-guidance}
\end{equation}
where $\mathbf J_k=\partial z_k/\partial\theta$, $\odot$ denotes elementwise multiplication, and $w_{\mathrm{SDS}}(t)=1-\alpha_t^2$. For fixed $\mathcal I_k$, $\partial z_k/\partial\theta_j=0$ for $j\notin\mathcal I_k$, with $\theta_j$ the parameter block of path $j$. Thus, masking limits residual support in latent space, while subset rendering limits the role branch's direct gradient to selected paths. Cropping a complete rendering can retain contributions from other groups; independent rendering removes those contributors from the local view before differentiation.

We sum nonempty-role contributions as $g_{\mathrm{role}}=\sum_{k:\mathcal I_k\ne\varnothing}g_k$. Unassigned paths receive no role-specific update, but remain subject to global guidance and SPDR. The restriction above therefore concerns the direct local gradient, rather than every update applied to the shared paths.

\begin{figure*}[!t]
\centering
\includegraphics[width=0.94\textwidth]{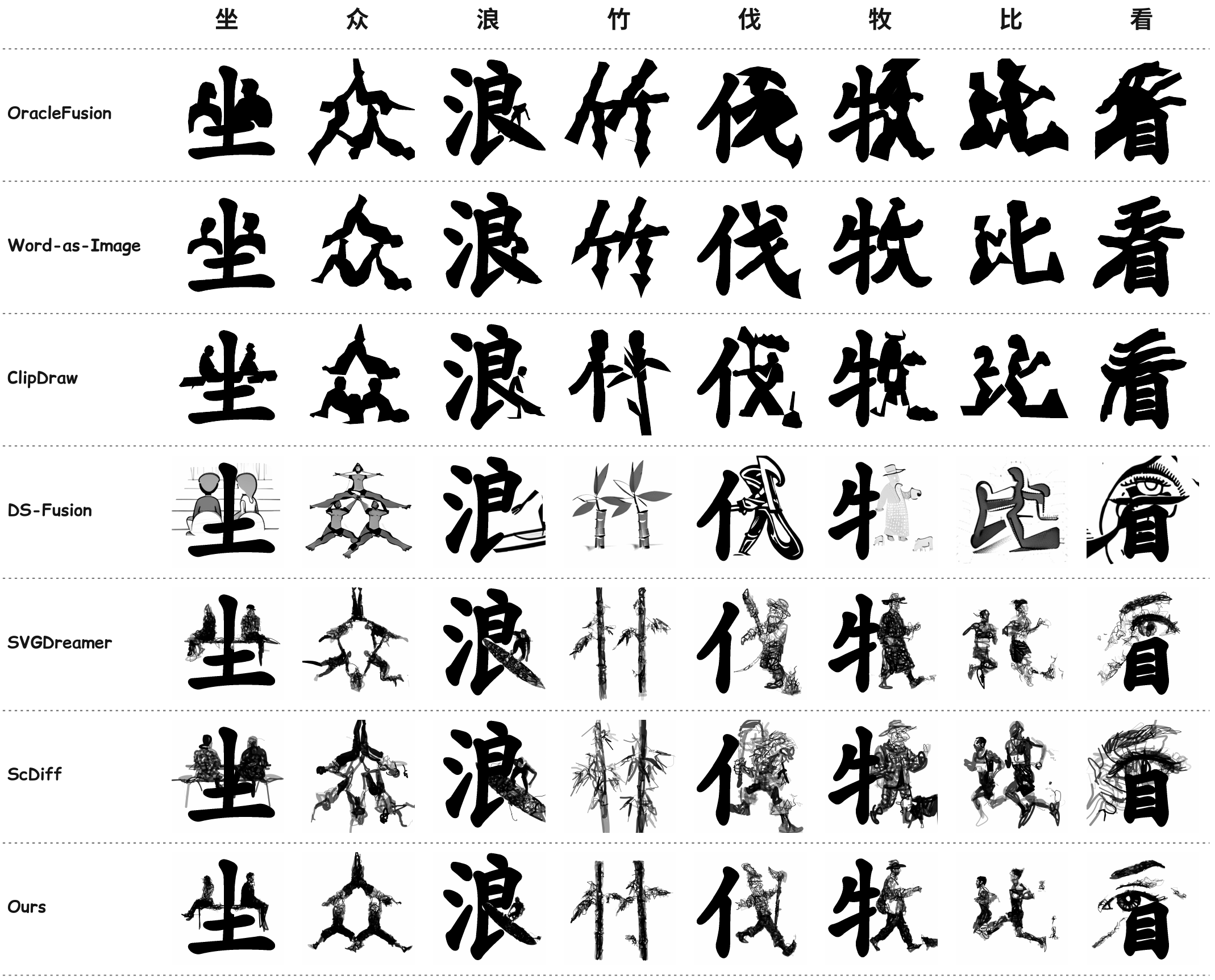}
\caption{Qualitative comparison of Chinese semantic typography with single and multiple scene roles. GlyphTune forms object contours through the assigned stroke groups while retaining the character arrangement. Multi-role examples illustrate the separation of neighboring figures within a single glyph.}
\label{fig:comparison}
\end{figure*}

\subsection{Joint Optimization and Output}
\label{sec:optimization}

Global guidance supervises the complete editable rendering with the scene description. For the VSD~\cite{prolificdreamer}, let $z=E(A(I_\theta))$, where $A$ denotes preprocessing and augmentation, and $\mathbf J=\partial z/\partial\theta$. The frozen teacher $\widehat\epsilon_\psi$ and LoRA-adapted denoiser $\epsilon_\phi$~\cite{lora} give
\begin{equation}
\begin{aligned}
g_{\mathrm{VSD}}=\mathbf J^{\top}\Big[w_{\mathrm{VSD}}(t)\big(&
\widehat\epsilon_\psi(z_t,t,y)\\
&-\epsilon_\phi(z_t,t,y)\big)\Big],
\end{aligned}
\label{eq:vsd}
\end{equation}
where $z_t=\alpha_tz+\sigma_t\epsilon$, $\epsilon\sim\mathcal N(0,\mathbf I)$, and $w_{\mathrm{VSD}}$ is the VSD timestep weight. Scene SDS uses the resized full rendering $I_{\mathrm{sc}}$, its latent $z_{\mathrm{sc}}=E(I_{\mathrm{sc}})$, and $\mathbf J_{\mathrm{sc}}=\partial z_{\mathrm{sc}}/\partial\theta$. With independent noise $\epsilon_{\mathrm{sc}}\sim\mathcal N(0,\mathbf I)$, let $z_{\mathrm{sc},t}=\alpha_tz_{\mathrm{sc}}+\sigma_t\epsilon_{\mathrm{sc}}$. Its gradient estimate is
\begin{equation}
\begin{aligned}
g_{\mathrm{scene}}^{\mathrm{SDS}}=\mathbf J_{\mathrm{sc}}^{\top}\Big[
&w_{\mathrm{SDS}}(t)\big(\\
&\widehat\epsilon_\psi(z_{\mathrm{sc},t},t,y)-\epsilon_{\mathrm{sc}}\big)\Big].
\end{aligned}
\label{eq:scene-guidance}
\end{equation}
VSD uses the teacher--adapted-denoiser residual, whereas SDS uses the teacher--noise residual. Scene SDS and PSSD share a timestep and use independent noise samples. The shared vector parameters receive
\begin{equation}
\begin{aligned}
g_\theta={}&g_{\mathrm{VSD}}
+\lambda_{\mathrm{scene}}g_{\mathrm{scene}}^{\mathrm{SDS}}
+\lambda_{\mathrm{role}}g_{\mathrm{role}}\\
&+\nabla_\theta\mathcal L_{\mathrm{SPDR}}.
\end{aligned}
\label{eq:joint-update}
\end{equation}
where $\lambda_{\mathrm{scene}}$ and $\lambda_{\mathrm{role}}$ scale the two SDS contributions. We hold distillation residuals fixed when differentiating vector parameters and train the LoRA denoiser separately on detached scene latents. Setting $\lambda_{\mathrm{role}}=0$ disables PSSD while retaining global guidance and SPDR.

Structural gradients reach control points through two routes: distance samples provide the support gradient directly, while coverage and occupancy differentiate the rendered foreground through DiffVG. These gradients and the semantic estimates update the same control-point representation. We export the optimized paths as editable SVG components and composite fixed reference strokes for complete-glyph visualization; the output geometry is the result of joint structural and semantic optimization.

\section{Experiments}
\label{sec:experiments}

Our experiments assess scene- and role-level semantic depiction alongside character retention. Comparisons measure image–text alignment and character recognition across methods. Structural ablations examine how point-, skeleton-, and region-level geometric control affects path organization, stroke-core coverage, and foreground occupancy. We further evaluate the incremental contribution of PSSD while keeping scene-level guidance and SPDR fixed.

\subsection{Metrics and Implementation Details}
\label{sec:experiment-setup}

Global CLIP (G-CLIP)~\cite{clip} and Global BLIP (G-BLIP)~\cite{blip} measure scene-level image--text similarity between the complete glyph and its scene description. Role BLIP (R-BLIP) measures regional image--text alignment by comparing reference-defined crops of the complete glyph with their corresponding role descriptions, averaging over valid roles within each case. All similarity scores are multiplied by 100.

EasyOCR~\cite{easyocr} exact-match accuracy (OCR) measures target-character recognition from the complete glyph. For structural ablations, we additionally report two reference-based diagnostics: centerline coverage (Cov.) and gap intrusion (Gap). Computed from binarized foreground, Cov.\ measures the fraction of the reference skeleton neighborhoods of selected strokes covered by generated foreground. Gap measures foreground occupancy in reference background bands outside the original glyph foreground and near the selected strokes. These diagnostics characterize stroke-core coverage and nearby foreground expansion and are interpreted jointly, with higher Cov.\ and lower Gap preferred. Foreground thresholding and evaluation-region construction are detailed in the supplementary material. OCR, Cov., and Gap are reported as percentages; for these metrics, absolute differences use percentage points (pp), and relative changes use percentages (\%).

We use Stable Diffusion 2.1 base~\cite{ldm} as the teacher and DiffVG~\cite{diffvg} for differentiable rendering. The default configuration optimizes 160 B\'ezier paths on a $600\times600$ canvas for 1,000 iterations. Adam~\cite{adam} updates vector parameters with $\beta_1=\beta_2=0.9$ and $\epsilon=10^{-6}$, while AdamW~\cite{adamw} trains the LoRA branch. The teacher uses a classifier-free guidance scale of 7.5; SDS updates start after a 150-iteration warm-up. Reference-field construction and local-view rendering details are provided in the supplementary material.

\begin{table}[!tb]
\caption{Quantitative comparison of Chinese semantic typography. GlyphTune achieves the highest scene- and role-level alignment scores among the evaluated methods. }
\label{tab:comparison}
\centering
\footnotesize
\begin{tabular*}{\columnwidth}{@{\extracolsep{\fill}}lrrrr@{}}
\toprule
Method & OCR$\uparrow$ & G-CLIP$\uparrow$ & G-BLIP$\uparrow$ & R-BLIP$\uparrow$ \\
\midrule
SVGDreamer~\cite{svgdreamer} & 46.30 & 22.09 & 39.28 & 36.67 \\
OracleFusion~\cite{oraclefusion} & 61.11 & 19.36 & 35.57 & 36.80 \\
Word-As-Image~\cite{wordasimage} & \textbf{74.07} & 17.98 & 33.23 & 34.98 \\
CLIPDraw~\cite{clipdraw} & 72.22 & 21.84 & 36.75 & 35.93 \\
DS-Fusion~\cite{dsfusion} & 40.74 & 21.15 & 38.49 & 36.45 \\
ScDiff~\cite{scdiff} & 46.30 & 21.80 & 39.21 & 36.72 \\
GlyphTune & 53.70 & \textbf{22.18} & \textbf{39.52} & \textbf{37.45} \\
\bottomrule
\end{tabular*}
\end{table}

\subsection{Comparison with Existing Methods}
\label{sec:comparisons}

We compare with OracleFusion, Word-As-Image, CLIPDraw, DS-Fusion, SVGDreamer, and ScDiff, using implementations adapted to Chinese semantic typography. These methods cover glyph-oriented synthesis and text-guided vector optimization.

\subsubsection*{Semantic Alignment and Character Recognition}
GlyphTune achieves the highest mean scores on all three semantic-alignment metrics among the evaluated methods (\cref{tab:comparison}). Relative to ScDiff, it improves OCR by 7.40 pp and R-BLIP by 0.73 points. GlyphTune also exceeds SVGDreamer in character recognition and all three semantic-alignment scores.

Word-As-Image obtains the highest OCR (74.07\%). Compared with this method, GlyphTune increases G-BLIP and R-BLIP by 6.29 and 2.47 points, respectively, while OCR is 20.37 pp lower. These results highlight the need to consider semantic alignment and character recognition jointly when evaluating semantic typography.

\subsubsection*{Stroke-Aligned Object Depiction}
In the examples shown in \cref{fig:comparison}, GlyphTune adapts selected stroke groups to depict object-specific contours, including stems and leaves in \emph{zhu} and an eye in \emph{kan}. The neighboring figures in the multi-role examples \emph{zuo} and \emph{zhong} are more visually separated than in the corresponding SVGDreamer and ScDiff outputs. DS-Fusion outputs contain additional background lines in \emph{zuo} and gray content beside the retained strokes in \emph{mu}. These examples illustrate how object contours can be incorporated into the reference stroke arrangement. Further examples appear in \cref{fig:additional-results} and the supplementary gallery.

\subsection{User Study}
\label{sec:user-study}

We assess subjective visual preference using selected outputs from our method and six task-adapted baselines. Given the target character and scene description, respondents choose among anonymously labeled candidates separately for overall visual quality, character legibility, and semantic matching. We analyze 44 complete questionnaires using case-balanced selection rates.

\begin{table}[!tb]
\caption{Case-balanced user preference rates (\%).  Best results are bold.}
\label{tab:user-study}
\centering
\footnotesize
\begin{tabular*}{\columnwidth}{@{\extracolsep{\fill}}lrrr@{}}
\toprule
Method & Overall$\uparrow$ & Legibility$\uparrow$ & Semantics$\uparrow$ \\
\midrule
SVGDreamer & 5.1 & 3.2 & 6.1 \\
OracleFusion & 2.8 & 3.0 & 2.5 \\
Word-As-Image & 6.7 & 16.7 & 6.0 \\
CLIPDraw & 3.2 & 3.2 & 3.0 \\
DS-Fusion & 7.2 & 6.1 & 8.5 \\
ScDiff & 3.4 & 1.1 & 6.1 \\
Ours & \textbf{71.6} & \textbf{66.7} & \textbf{67.8} \\
\bottomrule
\end{tabular*}
\end{table}

The evaluated outputs of our method receive the highest preference under all three criteria (\cref{tab:user-study}). Their margins over the strongest baseline are 64.4~pp for overall preference, 50.0~pp for legibility preference, and 59.3~pp for semantic matching. These judgments support the perceived integration of glyph structure and scene content in the evaluated examples, complementing automatic character recognition and image--text similarity.

\subsection{Analysis of Multi-Level Geometric Regularization}
\label{sec:geometry-analysis}

\begin{figure}[!tb]
\centering
\includegraphics[width=\linewidth]{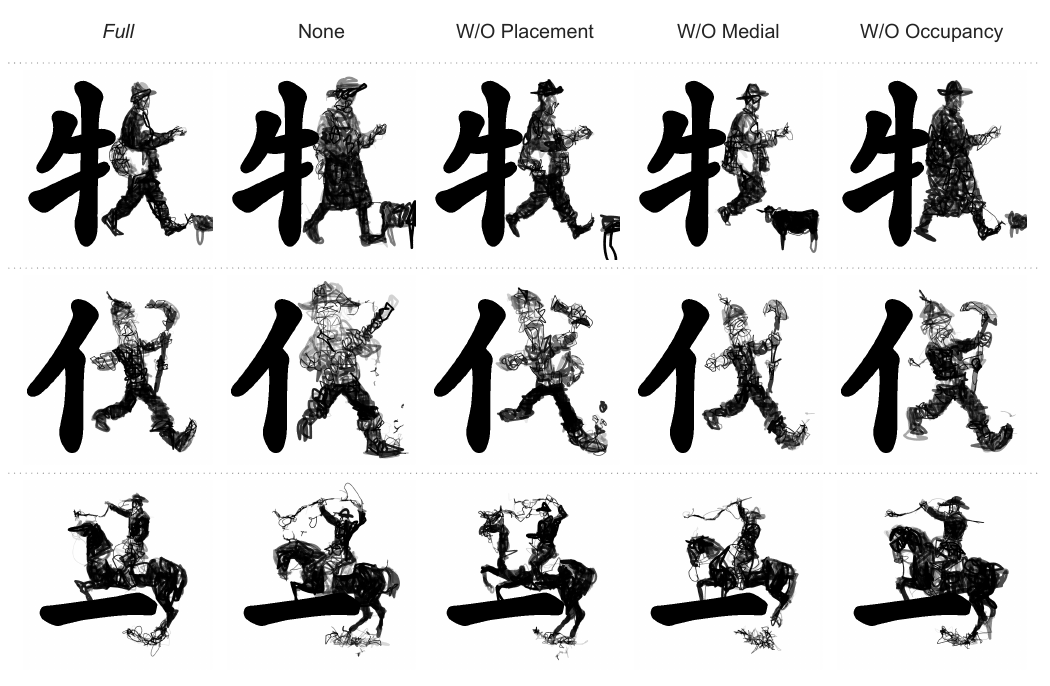}
\caption{Effects of SPDR on stroke deformation in \emph{mu}, \emph{fa}, and \emph{ma}. Columns show the full configuration, no structural control, and removal of placement, medial coverage, or occupancy. The examples contrast path organization, stroke-core retention, and inter-stroke separation.}
\label{fig:geometry-qual}
\end{figure}

With semantic guidance fixed, we examine the effects of point-level placement, skeleton-level coverage, and region-level occupancy control (\cref{tab:geometry,fig:geometry-qual}). Relative to None, Full increases OCR by 14.81~pp and Cov.\ by 10.33~pp, reduces Gap by 26.55~pp, and improves R-BLIP by 0.66 points. In the evaluated setting, these structural gains coexist with improved role-level semantic alignment.

\begin{table}[t]
\caption{SPDR component ablation with semantic guidance fixed. Full geometry enables all three structural groups; None removes them. Placement removal disables both structure-guided initialization and control-point regularization. OCR, Cov., and Gap are percentages; R-BLIP is scaled by 100.}
\label{tab:geometry}
\centering
\footnotesize
\begin{tabular*}{\columnwidth}{@{\extracolsep{\fill}}lrrrr@{}}
\toprule
Configuration & OCR$\uparrow$ & Cov.$\uparrow$ & Gap$\downarrow$ & R-BLIP$\uparrow$ \\
\midrule
None & 38.89 & 82.93 & 35.65 & 36.79 \\
w/o Placement & 50.00 & 92.19 & 10.53 & 36.80 \\
w/o Medial & 48.15 & 87.81 & \textbf{8.29} & 36.95 \\
w/o Occupancy & 42.59 & 93.08 & 24.88 & 37.15 \\
Full  & \textbf{53.70} & \textbf{93.26} & 9.10 & \textbf{37.45} \\
\bottomrule
\end{tabular*}
\end{table}

The placement ablation jointly disables structure-guided initialization and point-level support regularization, while retaining the skeleton- and region-level terms. OCR decreases by 3.70~pp, and isolated foreground fragments appear beside the figure in \emph{fa} (\cref{fig:geometry-qual}), illustrating less coherent path organization. This comparison supports the combined placement design; the observed difference cannot be attributed to support regularization alone.

Removing skeleton-level coverage reduces Cov.\ by 5.45~pp and OCR by 5.55~pp, although Gap decreases by 0.81~pp. The altered leg pose in \emph{mu} (\cref{fig:geometry-qual}) illustrates a redistribution of foreground relative to the reference stroke arrangement. Lower intrusion thus accompanies poorer core coverage and character recognition. This result supports the role of skeleton-level supervision in retaining foreground around reference stroke cores, beyond suppressing expansion into nearby background.

Removing region-level occupancy control increases Gap from 9.10\% to 24.88\% and lowers OCR by 11.11~pp, while Cov.\ remains close to Full (93.08\% versus 93.26\%). Overlapping ink accumulates around the torso and lower limbs in \emph{mu} (\cref{fig:geometry-qual}). These observations show that substantial foreground expansion can occur despite high core coverage, consistent with the one-sided coverage objective. The contrast supports complementary roles for skeleton-level coverage and region-level occupancy control in retaining stroke cores and limiting excess foreground.

\subsection{Analysis of Role-Level Semantic Guidance}
\label{sec:semantic-analysis}

We assess the incremental contribution of PSSD by disabling its role-conditioned SDS contribution while keeping the global VSD, scene SDS, and SPDR settings unchanged.

\begin{table}[t]
\caption{Contribution of PSSD beyond global guidance. Global VSD, scene SDS, and SPDR are fixed; disabling only role-conditioned SDS isolates its contribution to local semantic alignment. OCR is in percent; BLIP scores are scaled by 100.}
\label{tab:sds}
\centering
\footnotesize
\begin{tabular*}{\columnwidth}{@{\extracolsep{\fill}}lrrr@{}}
\toprule
Configuration & OCR$\uparrow$ & G-BLIP$\uparrow$ & R-BLIP$\uparrow$ \\
\midrule
w/o PSSD & \textbf{55.56} & 39.18 & 36.30 \\
Full  & 53.70 & \textbf{39.52} & \textbf{37.45} \\
\bottomrule
\end{tabular*}
\end{table}

Adding PSSD increases R-BLIP by 1.15 points and G-BLIP by 0.34 points (\cref{tab:sds}). The larger role-level gain is consistent with PSSD's local semantic objective, supporting improved image--text correspondence within the designated role regions. Under the evaluated configuration, improved role-level alignment is accompanied by a 1.86~pp decrease in OCR.

\subsection{Failure Cases}
\label{sec:failure-cases}

\begin{figure}[!tb]
\centering
\includegraphics[width=0.75\linewidth]{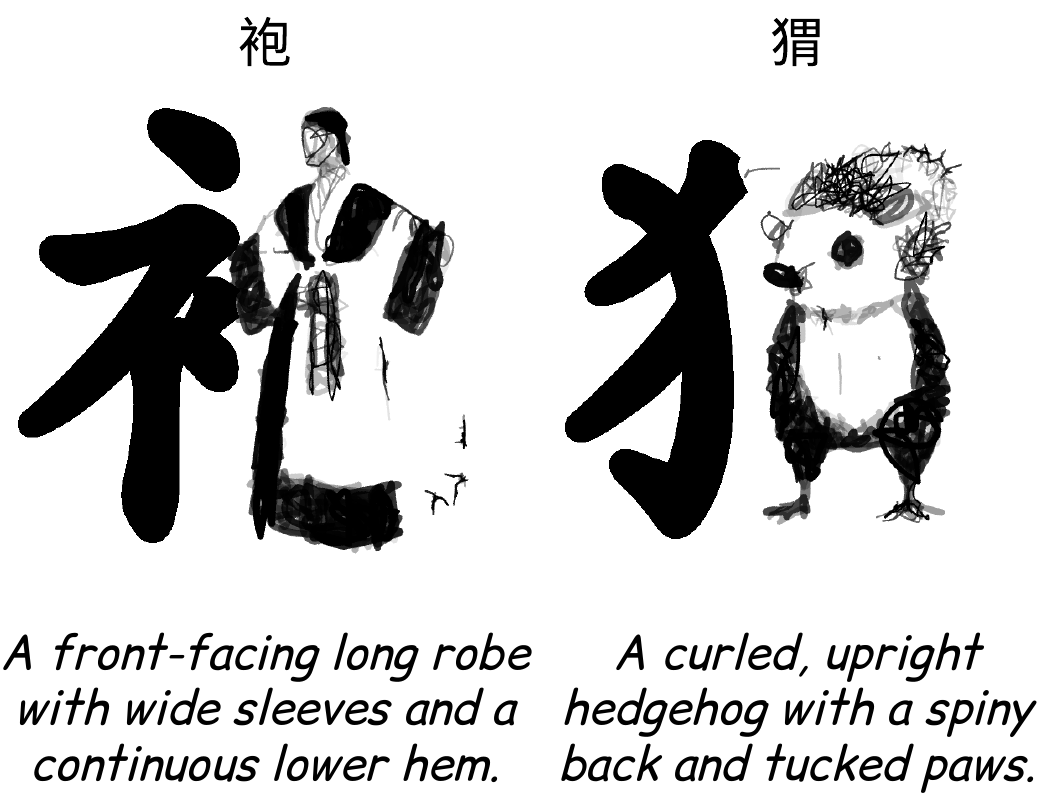}
\caption{Failure cases in contour coherence and attribute realization. The robe contains fragmented boundaries and overlapping interior paths; the hedgehog remains recognizable but does not realize the requested tucked-paw pose.}
\label{fig:failure}
\end{figure}

The robe in \cref{fig:failure} exhibits fragmented boundaries and overlapping interior paths, while the hedgehog remains recognizable but does not realize the requested tucked-paw pose. These contour failures illustrate that SPDR's soft constraints on path placement, stroke-core coverage, and foreground occupancy do not guarantee continuous object contours. The unmet pose requirement further shows that role-conditioned semantic guidance can support recognizable category-level depiction while leaving fine-grained attributes unrealized.

\section{Conclusion}
\label{sec:conclusion}

GlyphTune coordinates point-, skeleton-, and region-level geometric regularization with scene- and role-conditioned semantic guidance on shared vector paths to produce editable SVG components for scene-level Chinese semantic typography. The full framework achieves the highest mean scene- and role-level image--text alignment scores among the compared SOTA methods. Ablations support complementary roles for stroke-core coverage and foreground occupancy control, while PSSD provides additional role-level alignment gains accompanied by lower OCR in the evaluated configuration. Contour coherence and fine-grained pose realization remain challenges to be addressed in future work.

%% file: sec/X_suppl.tex
\clearpage
\renewcommand{\thepage}{S\arabic{page}}
\setcounter{page}{1}
\twocolumn[%
  \centering{\Large Supplementary Material\par}
  \vspace{0.5em}
]
\appendices
\setlength{\abovedisplayskip}{5pt plus 1pt minus 2pt}
\setlength{\belowdisplayskip}{5pt plus 1pt minus 2pt}
\setcounter{equation}{0}
\renewcommand{\theequation}{S\arabic{equation}}
\def\theHequation{supp.\arabic{equation}}
\setcounter{table}{0}
\renewcommand{\thetable}{S\arabic{table}}
\def\theHtable{supp.\arabic{table}}
\setcounter{figure}{0}
\renewcommand{\thefigure}{S\arabic{figure}}
\def\theHfigure{supp.\arabic{figure}}

\section{Extended Qualitative Gallery}

\begin{figure*}[t]
\centering
\includegraphics[width=0.92\textwidth]{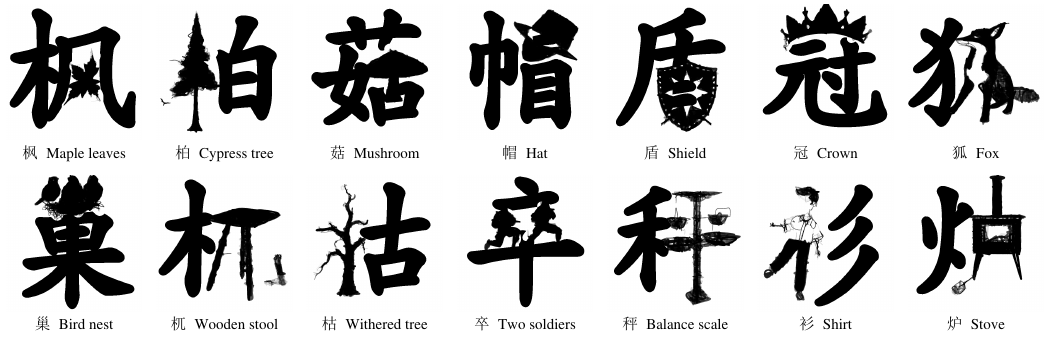}
\caption{Extended gallery of fourteen character--concept pairs, illustrating object depiction across varied stroke arrangements and semantic categories.}
\label{supp:fig:selected-gallery}
\end{figure*}

\Cref{supp:fig:selected-gallery} extends the main-paper gallery to fourteen character--concept pairs, including the five examples in \cref{fig:additional-results}. The examples show how different stroke groups accommodate object contours while retained strokes provide character context.

\section{Evaluation Details}

\subsubsection*{Metric Conventions}
OCR, centerline coverage, and gap intrusion are reported as percentages. Absolute differences use percentage points, whereas relative changes use percentages. CLIP and BLIP similarities are scaled by 100 and measure image--text alignment in their respective feature spaces.

\subsubsection*{Structural Diagnostics}
Foreground is binarized using a grayscale threshold of 128. Centerline coverage measures foreground within a three-pixel neighborhood of the selected-stroke skeletons. Gap intrusion measures foreground occupancy in reference background bands 3--15 pixels outside the original glyph and within 15 pixels of the selected strokes. These diagnostics distinguish missing stroke bodies from foreground expansion into surrounding spaces.

\section{Additional Implementation Details}

We detail the editable representation, structural reference fields, local-view construction, and gradient computation used in joint vector optimization.

\subsection{Vector Representation and Rendering}

\subsubsection*{Optimization and Output}
Only editable paths are rendered during optimization. Fixed reference-stroke masks are composited afterwards to produce complete-glyph previews and are not included in the exported SVG. Role--stroke associations are specified before optimization; the number of editable primitives need not match the number of reference strokes.

\subsection{SPDR Implementation}

\subsubsection*{Foreground Occupancy and Regional Means}
We compute all occupancy maps from the editable rendering. For RGB inputs in $[0,1]$, let $Y=0.299R+0.587G+0.114B$. The grayscale and contrast-based occupancy maps are defined as
\begin{equation}
\begin{aligned}
O_g(x)&=1-Y(x),\\
O(x)&=\sigma\!\left(10\left[\max_c|I_c(x)-b_c|-0.05\right]\right),
\end{aligned}
\label{supp:eq:occupancy}
\end{equation}
where $\sigma$ is the logistic sigmoid and $b$ denotes the rendering background, which is white in the ink setting. For RGBA inputs, both maps use the alpha channel. Because the contrast-based map is a soft foreground surrogate, its background value need not be zero. For a binary reference region $Q$, the normalized regional mean is
\begin{equation}
\langle f\rangle_Q=
\frac{\sum_{x\in\Omega}Q(x)f(x)}
{\sum_{x\in\Omega}Q(x)+\varepsilon},
\label{supp:eq:regional-mean}
\end{equation}
with $\varepsilon=10^{-6}$. Coverage terms are normalized analogously by the sum of their reference weights. Endpoint supervision encourages foreground coverage near reference endpoints without requiring the endpoints of generated paths to coincide with them.

\subsubsection*{Reference Coverage Weights}
We first map reference centerlines to the rendering canvas and then construct the coverage fields. For stroke $s$, let $d_s^{\mathrm{in}}=\operatorname{EDT}(M_s)$, where EDT denotes the Euclidean distance transform, and define
\begin{equation}
A_s(x)=\frac12+\frac12
\frac{d_s^{\mathrm{in}}(x)}
{\max_u d_s^{\mathrm{in}}(u)+\varepsilon}.
\label{supp:eq:width-modulation}
\end{equation}
For the line segments $\ell$ of $\Gamma_s$, the centerline field uses the distance $d(x,\ell)$ to the nearest point on each segment. The endpoint field uses the two centerline endpoints $\partial\Gamma_s$:
\begin{equation}
\begin{aligned}
G_s(x)&=\max_{\ell\in\operatorname{segments}(\Gamma_s)}
\exp\!\left[-\frac{d(x,\ell)^2}{2\sigma_c^2}\right],\\
E_s(x)&=m_e\max_{p\in\partial\Gamma_s}
\exp\!\left[-\frac{\|x-p\|^2}{2\sigma_e^2}\right].
\end{aligned}
\label{supp:eq:medial-fields}
\end{equation}
The bandwidths $\sigma_c,\sigma_e$ determine the extent of the reference neighborhoods, while the endpoint multiplier $m_e$ scales endpoint emphasis. With $M=\max_s M_s$,
\begin{equation}
\begin{aligned}
W_c&=\operatorname{clip}_{[0,1]}\!\left(M\max_s A_sG_s\right),\\
W_e&=\operatorname{clip}_{[0,1]}\!\left(M\max_s A_sE_s\right).
\end{aligned}
\label{supp:eq:medial-weights}
\end{equation}
The per-stroke fields are therefore combined by a maximum and restricted to the selected-stroke union.

For skeletal and branch weights, let $S=\operatorname{skeletonize}(M)$. If the skeleton is empty, $S$ is replaced by $M$. We detect branch locations from the eight-neighbor count, excluding the center pixel:
\begin{equation}
B(x)=S(x)\,\mathbf1\!\left[
\sum_{u\in\mathcal N_8(x)}S(u)\ge\tau_b\right].
\label{supp:eq:branch-reference}
\end{equation}
An empty branch set is replaced by $S$. Let $\operatorname{dilate}_d$ denote binary dilation with a square kernel of side length $\max(1,d)$. The resulting coverage weights are
\begin{equation}
W_s=M\,\operatorname{dilate}_{d_s}(S),
\qquad W_b=M\,\operatorname{dilate}_{d_b}(B).
\label{supp:eq:skeleton-weights}
\end{equation}
Here, $d_s,d_b$ specify the kernel side lengths, and $\tau_b$ is the branch-neighbor threshold. The implemented skeletal distance weight equals one on the dilated core, giving the binary $W_s$ above. The scalar coefficients in the main objective incorporate the outer group weights and their component multipliers. The saved ink configurations for the additional qualitative examples use $\sigma_c=8$, $\sigma_e=6$, $m_e=3$, $d_s=3$, $d_b=5$, and $\tau_b=3$.

\subsubsection*{Distance Fields and Boundary Matching}
Let $d_{\mathrm{in}}=\operatorname{EDT}(M)$ and $d_{\mathrm{out}}=\operatorname{EDT}(1-M)$, where EDT is the Euclidean distance transform. We normalize the signed field by its maximum absolute value:
\begin{equation}
D_M(x)=\frac{d_{\mathrm{in}}(x)-d_{\mathrm{out}}(x)}
{\max_{u\in\Omega}|d_{\mathrm{in}}(u)-d_{\mathrm{out}}(u)|}.
\label{supp:eq:distance-field}
\end{equation}
Degenerate zero fields remain zero. The path-placement support term clamps coordinates to the canvas and samples $D_M$ bilinearly. Image coordinates are mapped to the corresponding sampling grid. Once a coordinate saturates outside the canvas, clamping provides no gradient along that coordinate.

For interior pixels, $w_{\mathrm{in}}=D_M$. For exterior pixels, let $\rho_-=d_{\mathrm{out}}/\max_\Omega d_{\mathrm{out}}$; then $w_{\mathrm{out}}=1+2\rho_-^2$. The coefficient $\kappa$ controls exterior suppression, and boundary matching follows \cref{eq:boundary}. We use $\delta=0.1$, $a=10$, and $\eta_{\mathrm{bd}}=0.3$. The binary band is applied before averaging over the full canvas, so the denominator is $HW$. Skeleton and branch terms provide soft coverage supervision.

\subsubsection*{Auxiliary Occupancy Penalties}
Regional Occupancy Regularization combines overflow, contrast, and negative-space penalties:
\begin{equation}
\mathcal L_{\mathrm{occ,aux}}=
\lambda_{\mathrm{ov}}L_{\mathrm{ov}}
+\lambda_{\mathrm{ct}}L_{\mathrm{ct}}
+\lambda_{\mathrm{ns}}L_{\mathrm{ns}}.
\label{supp:eq:occupancy-aux}
\end{equation}
Disabled terms receive zero weight. The overflow penalty is the square of a weighted exterior mean, while the contrast penalty encourages distinct interior and exterior brightness:
\begin{equation}
\begin{aligned}
L_{\mathrm{ov}}&=\xi\left[\langle O(1+2\rho_-)\rangle_{1-M}\right]^2,\\
L_{\mathrm{ct}}&=\langle(Y-b_{\mathrm{in}})^2\rangle_M
+\langle(Y-b_{\mathrm{out}})^2\rangle_{1-M}.
\end{aligned}
\label{supp:eq:overflow-contrast}
\end{equation}
Here, $\xi$ scales the overflow penalty, and $b_{\mathrm{in}},b_{\mathrm{out}}$ specify the interior and exterior brightness targets.

For at least two valid selected stroke masks $M_i$, let $d_i=\operatorname{EDT}(1-M_i)$ and
$G=\mathbf1[d_{\min}\le\min_i d_i\le d_{\max}]$. This mask defines the reference background band used by the optimization loss. The diagnostic Gap score instead uses the evaluation band specified above. A reference gap skeleton $H=G\,\mathbf1[|d_{(1)}-d_{(2)}|<2]$ uses the two smallest stroke distances. If it contains fewer than 50 pixels, it is supplemented with the skeleton of $G$. With $\rho_H=\operatorname{EDT}(1-H)/(\max_\Omega\operatorname{EDT}(1-H)+\varepsilon)$ and $r=\max(e^{-6\alpha\rho_H},0.5)$,
\begin{equation}
\begin{aligned}
L_{\mathrm{ns}}={}&2\langle rO\rangle_G+\mu\langle O\rangle_H
+\langle\varphi(O)\rangle_G,\\
\varphi(o)={}&\beta o^2+0.3o^3+\gamma(e^{3o}-1)\\
&+10\,\mathbf1[h>0]\,o\,\mathbf1[o>h].
\end{aligned}
\label{supp:eq:negative-space}
\end{equation}
The nonnegative coefficients $\alpha,\mu,\beta,\gamma$ and threshold $h$ control distance decay and occupancy penalties; $\gamma=0$ disables the exponential term, and $h=0$ disables thresholding. The quantities $d_{\min},d_{\max}$ set the band range. With fewer than two valid stroke masks, $L_{\mathrm{ns}}=0$. All auxiliary terms belong to Regional Occupancy Regularization.

\subsection{PSSD and Joint Optimization}

\subsubsection*{Role Assignment and Local Views}
Each ink path is associated with one shape group. For path $i$ and role $k$, the assignment count is $n_{ik}=\sum_{p\in P_i}M_k(q(p))$, where $P_i$ includes all stored path points. The map $q$ rescales canvas coordinates to the mask resolution, rounds to the nearest pixel, and clips the result to the mask bounds. Each path is assigned exclusively to the earliest role with the largest positive count. Paths with zero count in every mask remain unassigned. Assignments are recomputed before each local update and held fixed during differentiation.

Unassigned paths receive no role-specific updates, and empty path subsets are skipped. Local gradients are summed across nonempty roles without normalization by the number of roles. For a batch of $B$ vector particles, the implementation averages the summed local losses over $B$. To form each local view, we independently render its selected paths, crop a fixed-margin box around the reference role mask, pad the crop to a square with a white background, and resize it to the diffusion input resolution. The dilated role mask undergoes the same crop and square padding, with zero fill, before resizing to latent resolution.

\subsubsection*{Gradient Handling}
Local and global views share path control points and colors. For ink paths, local rendering uses detached stroke widths multiplied by four, whereas global rendering retains the original widths. Consequently, the local view provides no gradient update to stroke width. Noise predictions and distillation residuals are held fixed when differentiating the vector parameters. Scene SDS and PSSD use a shared timestep with independently sampled Gaussian noise.

Path clipping and reinitialization are handled as separate optimization operations. LoRA denoising training uses detached scene latents and follows the prediction parameterization of the scheduler. The PSSD ablation sets the local SDS contribution to zero while retaining global VSD, scene SDS, and the same warm-up schedule.